\documentclass[sigconf]{acmart}
\AtBeginDocument{%
  }

\copyrightyear{2027}
\acmYear{2027}
\setcopyright{cc}
\setcctype{by}
\acmConference[HRI '27]{Proceedings of the 2027 ACM/IEEE International Conference on Human-Robot Interaction}{March 8--12, 2027}{Santa Clara, CA, USA}
\acmBooktitle{Proceedings of the 2027 ACM/IEEE International Conference on Human-Robot Interaction (HRI '27), March 8--12, 2027, Santa Clara, CA, USA}
\acmDOI{10.1145/3833868.3874493}
\acmISBN{979-8-4007-2893-8/2027/03}

\usepackage{enumitem}
\usepackage{balance}

\usepackage[most]{tcolorbox}

\newtcolorbox{promptbox}[1]{
  colback=gray!5,
  colframe=gray!40,
  boxrule=0.4pt,
  arc=2pt,
  left=5pt,
  right=5pt,
  top=4pt,
  bottom=4pt,
  title={#1},
  fonttitle=\bfseries\small,
  fontupper=\small\ttfamily,
  breakable
}

\begin{document}

\title{Sync or Sink: Conversational Pace Matching \\for Human-Robot Collaboration}

\author{Yifan Yin}
\authornotemark[1]
\makeatletter
\g@addto@macro\@authornotes{\footnotetext[1]{These authors contributed equally to this work.}}
\makeatother
\email{yyin34@jhu.edu}
\affiliation{%
  \institution{Johns Hopkins University}
  \city{Baltimore}
  \state{Maryland}
  \country{USA}
}

\author{Binze Li}
\authornotemark[1]
\email{bli91@jh.edu}
\affiliation{%
  \institution{Johns Hopkins University}
  \city{Baltimore}
  \state{Maryland}
  \country{USA}
}

\author{Shiye Cao}
\authornotemark[1]
\email{scao14@jhu.edu}
\affiliation{%
  \institution{Johns Hopkins University}
  \city{Baltimore}
  \state{Maryland}
  \country{USA}
}

\author{Katherine Guerrerio}
\email{kguerre6@jh.edu}
\affiliation{%
  \institution{Johns Hopkins University}
  \city{Baltimore}
  \state{Maryland}
  \country{USA}
}

\author{Seokhyun Baek}
\email{sbaek19@jh.edu}
\affiliation{%
  \institution{Johns Hopkins University}
  \city{Baltimore}
  \state{Maryland}
  \country{USA}
}

\author{Tianmin Shu}
\email{tianmin.shu@jhu.edu}
\affiliation{%
  \institution{Johns Hopkins University}
  \city{Baltimore}
  \state{Maryland}
  \country{USA}
}

\author{Chien-Ming Huang}
\email{cmhuang@cs.jhu.edu}
\affiliation{%
  \institution{Johns Hopkins University}
  \city{Baltimore}
  \state{Maryland}
  \country{USA}
}

\renewcommand{\shortauthors}{Yin et al.}

\begin{abstract}
Conversations are intrinsically dynamic: emotions, topics, task needs, and interpersonal relationships continuously change as an interaction unfolds. These changes create shifting communication demands, requiring people to continually adjust how they exchange information. Humans are known to be inherently good at managing conversation. To better understand how people adapt to changing conversational dynamics, we analyze two corpora of collaborative dialogue and characterize conversational pace along three measurable dimensions: speech rate, utterance length, and lexical density. We find that conversational pace varies substantially within conversations and that conversational partners adjust their paces to match each other over the course of the conversation. Inspired by this, we developed an adaptive conversational pace matching policy for an LLM-powered social robot, enabling it to continuously adjust its conversational pace to its partner. We then evaluate the robot in a human-robot teaming task. Our results show that pace matching made the robot's pace better suited to the moment, reduced how often participants interrupted it, and led them to perceive it as a better teammate. We discuss our findings and their implications for designing socially aware adaptive conversational robots.
\end{abstract}

\begin{CCSXML}
<ccs2012>
   <concept>
       <concept_id>10010520.10010553.10010554</concept_id>
       <concept_desc>Computer systems organization~Robotics</concept_desc>
       <concept_significance>500</concept_significance>
       </concept>
   <concept>
       <concept_id>10003120.10003121.10011748</concept_id>
       <concept_desc>Human-centered computing~Empirical studies in HCI</concept_desc>
       <concept_significance>500</concept_significance>
       </concept>
 </ccs2012>
\end{CCSXML}

\ccsdesc[500]{Computer systems organization~Robotics}
\ccsdesc[500]{Human-centered computing~Empirical studies in HCI}
\keywords{Conversational Pace, Pace adaptation, Conversational Robot, Human-Robot Collaboration}

\begin{teaserfigure}
    \vspace{4pt}
    \centering
    \includegraphics[width=\linewidth,
      alt={A six-minute timeline of one Desert Survival session with four dialogue cards above it. Before the warning, at 0:38 the participant takes a long, hesitant turn (169 words per minute, 32 words, 51\% lexical density), and at 0:58 the robot replies at a similar pace (138 words per minute, 33 words, 45\% density). Just after the 3-minute mark, a red alert reading ``Heavy smoke detected! Vehicle exploding in 3 minutes!!!'' appears above a photo of a participant at a desk with a monitor and a small tabletop robot. After the warning, at 3:28 the participant speaks faster and more briefly (305 words per minute, up 80.5\%; 18 words, down 43.8\%; 63\% density, up 23.5\%), and at 3:33 the robot follows (227 words per minute, up 64.5\%; 21 words, down 36.4\%; 57\% density, up 26.7\%).}]{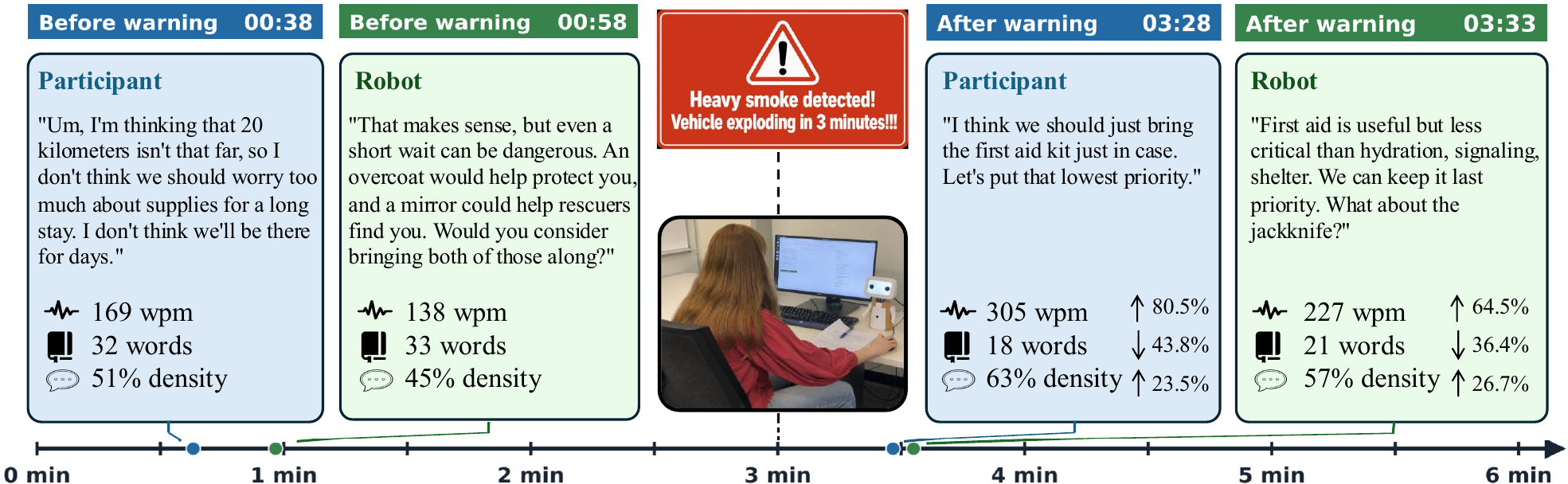}
    \caption{Conversational pace matching. As task demands evolve, the participant changes pace and the robot adapts its \mbox{\raisebox{-0.25em}{\includegraphics[height=1.2em,alt={speech rate icon}]{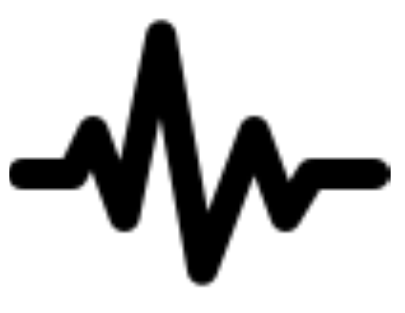}}~speech rate}, \mbox{\raisebox{-0.25em}{\includegraphics[height=1.2em,alt={utterance length icon}]{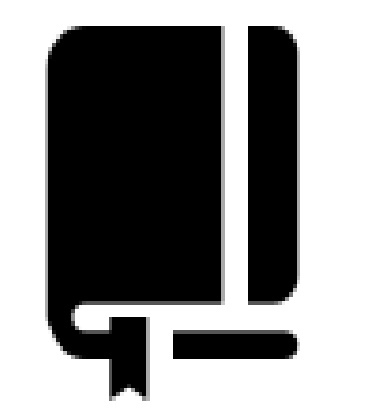}}~utterance length}, and \mbox{\raisebox{-0.25em}{\includegraphics[height=1.2em,alt={lexical density icon}]{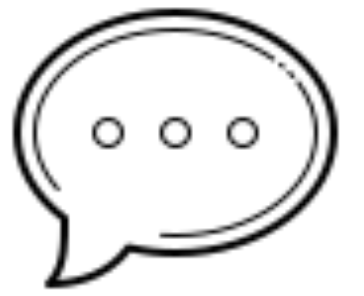}}~lexical density}. Here, urgency leads to faster, shorter, and denser communication.}
    \Description{A six-minute timeline of one Desert Survival session with four
    dialogue cards above it. Before the warning, at 0:38 the participant takes a
    long, hesitant turn (169 words per minute, 32 words, 51\% lexical density),
    and at 0:58 the robot replies at a similar pace (138 words per minute,
    33 words, 45\% density). Just after the 3-minute mark, a red alert reading
    ``Heavy smoke detected! Vehicle exploding in 3 minutes!!!'' appears above a
    photo of a participant at a desk with a monitor and a small tabletop robot.
    After the warning, at 3:28 the participant speaks faster and more briefly
    (305 words per minute, up 80.5\%; 18 words, down 43.8\%; 63\% density,
    up 23.5\%), and at 3:33 the robot follows (227 words per minute, up 64.5\%;
    21 words, down 36.4\%; 57\% density, up 26.7\%).}
    \label{fig:teaser}
    \vspace{16pt}
\end{teaserfigure}

\maketitle

\section{Introduction}
How people pace their communication depends on the context of the interaction. When explaining a concept to someone encountering it for the first time, a speaker may slow down and provide more detail. With a colleague who is already familiar with the concept, the same speaker may communicate it much more quickly and concisely. The pace of the conversation may also depend on factors such as the urgency of the situation, intensity of conversation, social familiarity, and nature of the setting and task context. These factors can change over the course of a conversation, leading speakers to adjust their pace as the interaction unfolds. Existing robots, however, often deliver speech at a predetermined pace that remains unchanged, even when the needs of the interaction evolve.

Prior work has shown that human speakers adapt to each other across many levels of language, including lexical choice, syntactic structure,
linguistic style, and acoustic-prosodic behavior~\cite{brennan1996conceptual,branigan2000syntactic,niederhoffer2002linguistic,levitan2011measuring,street1984speech}. However, these studies generally examine specific forms of adaptation separately, rather than systematically characterizing how conversational pace changes and coordinates across multiple measures~\cite{manson2013convergence,menshikova2021lexical}. A similar pattern appears in research on conversational robots. Prior systems adapt \emph{turn-taking timing} to support conversational responsiveness ~\cite{ekstedt2020turngpt,skantze2025applying,cao2025interruption}, \emph{acoustic-prosodic properties} to promote rapport or learning ~\cite{levitan2016implementing,lubold2018automated,kory2019exploring}, and \emph{response amount and detail} based on workload, user knowledge, or interaction feedback ~\cite{wen2024adaptivevoice,gebelli2025personalised,song2026you}. Pre-LLM style-matching agents adapt a holistic style (e.g., pronoun use, repetition, utterance length, and prosody) toward overall similarity with the user~\cite{hoegen2019end,thomas2020expressions}. None of these approaches treats conversational pace as a construct with an explicit target for each of its dimensions, and it is unclear whether modern LLM-powered conversational robots still need explicit pace adaptation in collaboration.

In this work, we instead focus on conversational pace as a dynamic aspect of communication, and we aim to build a conversational robot that adapts to changing interaction dynamics to support smoother and more effective human--robot collaboration. We pursue this research goal through two studies. Study 1 analyzes 54 dyadic
task-oriented conversations from two established corpora, together with 11 real-world conversations from YouTube. We
characterize conversational pace along three dimensions: \emph{speech rate}, capturing how fast people speak; \emph{utterance length}, capturing how much they say; and \emph{lexical density}, capturing how densely information is
conveyed~\cite{aylett2004smooth,pellegrino2011across,clark1986referring}, which is also a dimension absent from prior style matching. We use our learnings from Study 1 to inform an online control policy for an LLM-powered tabletop social robot that matches the pace of their conversational partner. Study 2 evaluates the effects of the pace-matching robot on the conversational flow, user perception of the robot and teamwork with 43 participants in a human-robot co-decision-making setting (Fig.~\ref{fig:teaser}). This work makes three key contributions:
 
\begin{itemize}[leftmargin=*]
  \item Empirically-grounded characterization of conversational pace along three dimensions, showing that human conversational partners fluidly match each other's speech rate, lexical density, and utterance length during conversation.
  
  \item A conversational pace-matching system that produces robot conversational behavior perceived as better suited to the moment by translating human pace-adaptive patterns into online control of an LLM-powered social robot.
  
  \item Empirical evidence that conversational pace matching improves the human--robot collaboration experience with an LLM-powered social robot, reducing interruptions and leading to perceptions of the robot as a better teammate.
\end{itemize}

\section{Related Work}

\subsection{Conversational Pace in Dialogue}

The pace of dialogue has been studied not as a single quantity, but as a set of
related properties governing how quickly speech is produced and how much of a
message it carries. Speech rate varies across speakers and within the same speaker over the course of a conversation~\cite{yuan2006towards,jacewicz2009articulation}, and speakers tend to produce predictable material more quickly while slowing down around more informative material~\cite{aylett2004smooth,pellegrino2011across}. Speakers also vary in how much they contribute in each turn~\cite{clark1986referring} and in how densely their utterances contain information-bearing words~\cite{ure1971lexical,johansson2008lexical}. These properties are also sensitive to the demands of the task, with teams moving from explicit discussion to implicit coordination under time constraints~\cite{serfaty1993adaptation,entin1999adaptive}. Pace is therefore better understood as a property of the moment in a dialogue than as a trait of the speaker.

\subsection{Adaptation in Human Dialogue} 
Prior work in linguistics and cognitive science has characterized dialogue as
an adaptive process, whether framed as socially motivated accommodation to a
partner~\cite{giles1991accommodation}, as automatic alignment of linguistic
representations across levels of language~\cite{pickering2004toward}, or as
speakers designing utterances for what an addressee is taken to know~\cite{isaacs1987references,clark1986referring}. Such adaptation has been
reported across many aspects of a speaker's behavior: partners have been shown to settle on shared terms for objects they refer to repeatedly~\cite{brennan1996conceptual}, to reuse each other's syntactic
structures~\cite{branigan2000syntactic},  to match function words and stylistic
markers~\cite{niederhoffer2002linguistic,danescu2011mark}, to converge
acoustically in pitch, intensity, and speech rate~\cite{levitan2011measuring,street1984speech}, and to converge in pause and
turn duration~\cite{matarazzo1963interviewer}. Such adaptation has also been
linked to collaborative outcomes, with dyads whose speech rates converged over a
conversation found to be more likely to cooperate
afterward~\cite{manson2013convergence}. These adjustments, however, have largely been studied one dimension of pace at a time and summarized as a single degree of convergence per conversation~\cite{manson2013convergence,menshikova2021lexical}, leaving less
known about how the dimensions move together as a shared task unfolds.

\subsection{Adaptive Conversational Robots} 

Conversational robots that interact with people have been made adaptive along many
dimensions. Some systems adapt the nonverbal behavior that accompanies their speech, averting gaze at the points where a human speaker would and using gaze to manage the
floor~\cite{admoni2017social,andrist2014conversational}. Some respond to the
user's affective state over the course of a dialogue~\cite{gordon2016affective}. Within speech itself, robots have been built to adapt \emph{when} they take the floor~\cite{ekstedt2020turngpt,skantze2025applying,gervits2020s,cao2025interruption} and \emph{how} they speak, for example by matching the user's pitch, intensity, and speech rate~\cite{levitan2016implementing,lubold2018automated,kory2019exploring}, by adapting a holistic conversational style toward overall similarity with the user~\cite{hoegen2019end,thomas2020expressions}, or by slowing their speech when physiological signals predict imminent disengagement~\cite{zhao2026anticipating}. A further line adapts \emph{what} and
\emph{how much} a robot says, by shortening messages under estimated
workload~\cite{wen2024adaptivevoice}, tuning explanation detail to user
knowledge~\cite{gebelli2025personalised}, or optimizing rate and verbosity from
interaction-level rewards~\cite{song2026you}. In these systems, the amount and
density of what the robot says are driven by a stored profile, a sensed proxy,
or a post-hoc reward rather than by the partner's speech as it unfolds.
This limitation is especially relevant for LLM-based robots, since language models can produce lengthy responses~\cite{saito2023verbosity} and current platforms address
this with a fixed word cap in the system prompt~\cite{bellaire2026botson}. To address this gap, we first characterize how human partners coordinate these dimensions of conversational pace (Section~\ref{sec:analysis}), and then use the resulting patterns to adapt the robot's pace online based on the partner's ongoing speech.

\section{Study 1: Characterizing Coordination Patterns in Human Collaborative Dialogue}
\label{sec:analysis}

To ground the robot's behavior in how people actually talk, Study~1 examines how people manage conversational pace while working together on a shared task. We characterize pace along three dimensions: \emph{speech rate}, \emph{utterance length}, and \emph{lexical density}. We analyze 54 dyadic task-oriented conversations from two established corpora and 11 real-world conversations. We first confirm that speakers' pace changes over the course of a collaboration task. We then explore how speakers in the same conversation coordinate with each other as their pace changes.

\subsection{Conversational Data}

We analyze two established corpora of dyadic, task-oriented dialogue --- \textbf{Portal Co-op}~\cite{tomlin2025characterizing} and \textbf{Map Task}~\cite{thompson1993hcrc} --- which together form our \emph{task corpus} (54 conversations, 10{,}350 turns, 346 minutes). Because both were collected in laboratory settings, we complemented them with a \emph{validation set} of 11 real-world conversations sampled from YouTube videos to test whether the observed patterns generalize beyond controlled tasks. 

\begin{itemize}[leftmargin=*]
  \item In \textbf{Portal Co-op} ($n = 29$ conversations, 5{,}740 turns, 158
    minutes)~\cite{tomlin2025characterizing}, pairs collaboratively solve puzzles in the two-player mode of \emph{Portal 2}. Each player has a different view of the shared environment, and most puzzles require coordinated actions.
  \item In \textbf{Map Task} ($n = 25$ conversations, 4{,}610 turns, 187
    minutes)~\cite{thompson1993hcrc}, one partner describes a route shown on their map to another partner, who needs to reproduce it on a map without the route.
    \item In the \textbf{Validation Set} ($n = 11$ conversations, 2{,}733
    turns, 113 minutes), people collaborate in real-world settings recorded and published on YouTube, spanning board games, debate, physical tasks,
    professional esports, and cooperative video games. We selected these videos based on popularity while maintaining coverage of diverse collaborative scenarios, settings, social relations, and speaker counts (Appendix~A.3).\footnote{Code and Appendix available at: \url{https://github.com/intuitivecomputing/Conversational-Pace-Matching-for-Human-Robot-Collaboration}.} 
\end{itemize}

\subsection{Measuring Conversational Pace}

We measured conversational pace along three dimensions: \textit{speech rate}, \textit{utterance length}, and \textit{lexical density}, all computed
automatically from time-aligned transcripts. \textbf{Speech rate} captures how fast a speaker is speaking, measured in words per minute (WPM) from the number of words produced and their speaking duration~\cite{yuan2006towards}. We treat speech rate as a continuous state: when a speaker is silent, their most recently observed rate is carried forward until they speak again. Speech rate alone does not fix how much of a message reaches a partner, since speakers trade rate against
information density~\cite{aylett2004smooth,pellegrino2011across} and vary widely in how much they put into a turn~\cite{clark1986referring}, so all three are needed to characterize pace. \textbf{Utterance length} captures the length of the speaker's turn, measured as the total number of words in the speaker's utterance. 
\textbf{Lexical density} captures how densely those words carry information, measured as the proportion of information-bearing words~\cite{ure1971lexical}. We tokenize and part-of-speech tag utterances using NLTK~\cite{bird2009natural}, treating nouns, verbs, adjectives, adverbs, and numerals as information-bearing while excluding auxiliaries, modals, fillers, and backchannels.

For analysis, we aggregate each of the three dimensions over fixed one-minute windows. Each conversation is cut into consecutive minutes, and every turn falling inside a slice is aggregated into a single value for that minute. Aggregating also reduces the instability of individual turns, which are sometimes only one or two words long. Appendix~A gives formal definitions, the aggregation rule, and the treatment of silence and overlap. 

\subsection{Characterizing Pace Adaptation} 

Before examining adaptation between partners, we first validate that conversational pace is not fixed over the interaction. We measure this \textbf{within-speaker variation} as the standard deviation of the speaker's values across one-minute windows. We then examine whether changes in conversational pace are coordinated between partners by measuring \textbf{synchrony}: the moment-to-moment co-movement of both speakers, following Levitan and Hirschberg~\cite{levitan2011measuring}.
Synchrony is the Pearson correlation between the two speakers' values across windows in which both speakers spoke, so a positive value means the partners rise and fall together within the same minute. A conversation had to contain at least five such slices to yield a coefficient, which left 45 of the 54 conversations. Coefficients were converted to Fisher's $z$ before averaging and testing. 

To test whether the observed synchrony reflects coordination between conversational partners rather than variation that could arise without coordination, we compare each real conversation against two baselines. 

\begin{itemize}[leftmargin=*]
\item \textbf{Baseline 1: Random.} We replace one speaker's turns with turns randomly sampled from other conversations in the task corpus. This preserves natural variation in conversational pace while breaking the relationship between the original partners. We repeat this procedure 999 times for each speaker, yielding 1,998 comparisons per conversation. The comparison to the Random baseline shows whether the real human speaker's synchrony adapts their pace more than chance. 

\item \textbf{Baseline 2: Flat.} We hold one speaker's pace constant at their conversation-level average, creating a comparison in which that speaker does not vary their pace over time. The comparison to the Flat baseline shows whether the real human speaker's synchrony adapts their pace more than a static speaker (similar to that of state-of-the-art robots) 

\end{itemize} 

\subsection{Findings}
The two source corpora differed on all three dimensions: Portal Co-op speakers talked faster than Map Task speakers, but produced fewer words per minute-long slice and had lower lexical density (Appendix~A.4). Values are $z$-scored within their source corpus, so this level difference between the two settings is removed by construction.

\subsubsection{Conversational Pace Varies within a Conversation}

We first validate that speakers do not hold a steady pace within a conversation. 
The within-speaker standard deviation averaged 31.9 WPM for speech rate, 26.4 words for utterance length, and 3.94\% for lexical density. The average difference between a speaker's highest and lowest values within a conversation was 86.3 WPM, 73.1 words, and 10.9\%, respectively. We observed greater within-conversation variation in the validation set ($SD = 59.0$, $40.1$, and $4.91$
respectively), so the variation is not an artifact of the laboratory
tasks. These descriptive results confirm that all three dimensions vary within a conversation, establishing the variation needed to examine whether partners coordinate their pace over time.

\subsubsection{Partners Move Together on All Three Dimensions}
\begin{figure}
    \centering
    \includegraphics[width=1\linewidth,
      alt={Three line charts, one per dimension, each plotting two speakers over five minutes of a single conversation. Both lines dip in the third minute and climb through the fifth on speech rate, fall together to their lowest values in the fifth minute on utterance length, and track each other closely minute to minute on lexical density. In every panel the speaker's line leaves the shaded one-standard-deviation band around their own mean.}]{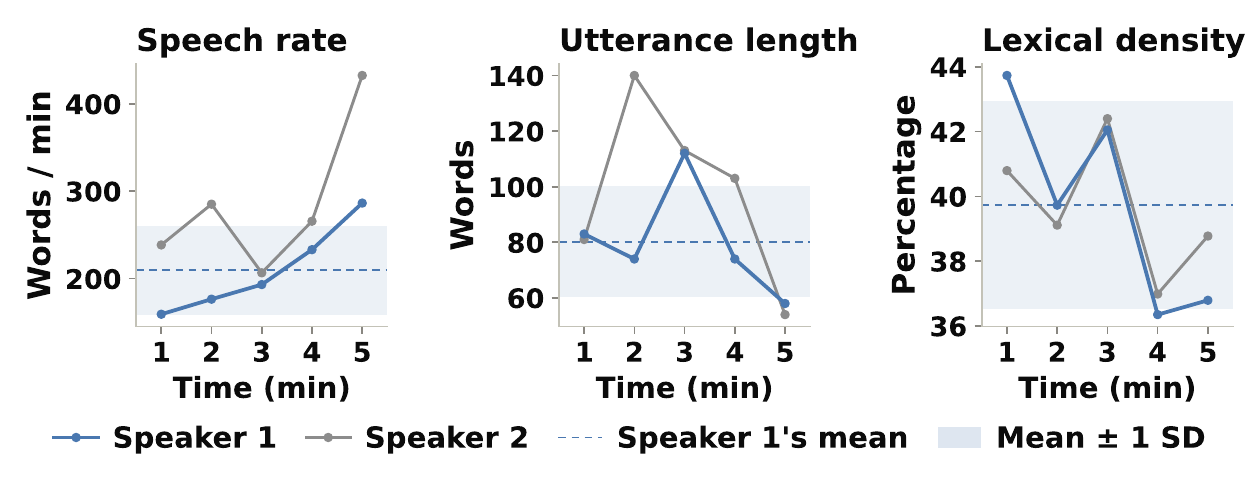}
    \caption{Illustrative example of two speakers from the same Portal Co-op conversation matching each other's speech rate, utterance length, and lexical density over time.}
    \Description{Three line charts, one per dimension, each plotting two
    speakers over five minutes of a single conversation. Both lines dip in
    the third minute and climb through the fifth on speech rate, fall
    together to their lowest values in the fifth minute on utterance
    length, and track each other closely minute to minute on lexical
    density. In every panel the speaker's line leaves the shaded
    one-standard-deviation band around their own mean.}
    \label{fig:example}
\end{figure}

We next examine whether the changes in pace are coordinated between partners. For each conversation, we compare the observed synchrony between partners against the two baselines using one-sided paired $t$-tests ($\alpha = .05$), reporting Cohen's $d$. In natural human conversation, partners may synchronize their pace as the interaction unfolds; this coordination becomes clearer when we compare real conversational partners with baselines that disrupt the relationship between them.
In the task corpus, real conversational partners showed stronger synchrony than both baselines on all three dimensions (Table~\ref{tab:synchrony}): speech
rate ($p \le .013$), utterance length ($p \le .005$), and lexical density ($p = .007$).
The two baselines produced nearly identical estimates, so the finding does not rest on how the baseline is built. This pattern indicates that real conversational partners exhibit stronger moment-to-moment coordination in conversational pace than when the relationship between their behaviors is disrupted. Figure~\ref{fig:example} shows this pattern in a single conversation, where the two speakers' traces rise and fall together on all three dimensions. On the validation set, synchrony again exceeded both baselines on all three dimensions (Table~\ref{tab:synchrony}). The same coordination therefore holds in natural conversations outside the laboratory.

\begin{table}[t]
\caption{Synchrony in Fisher's $z$ against both baselines for the task corpus ($n = 45$) and the validation set ($n = 11$).
$\Delta z$ is the mean per-conversation difference between the observed
coefficient and the baseline. $^{*}p<.05$, $^{**}p<.01$.}
\label{tab:synchrony}
\small
\begin{tabular}{@{}lll rrrl@{}}
\toprule
Set & Quantity & Baseline & $\Delta z$ & $d$ & $t$ & $p$ \\
\midrule
Task            & Speech rate      & Random & $+0.178$ & $0.35$ & $2.32$ & $.012^{*}$ \\
corpus          &                  & Flat & $+0.176$ & $0.35$ & $2.32$ & $.013^{*}$ \\
($df=44$)       & Utterance length & Random & $+0.257$ & $0.42$ & $2.80$ & $.004^{**}$ \\
                &                  & Flat & $+0.236$ & $0.40$ & $2.66$ & $.005^{**}$ \\
                & Lexical density  & Random & $+0.200$ & $0.38$ & $2.55$ & $.007^{**}$ \\
                &                  & Flat & $+0.200$ & $0.38$ & $2.53$ & $.007^{**}$ \\
\midrule
Validation      & Speech rate      & Random & $+0.288$ & $0.57$ & $1.90$ & $.044^{*}$ \\
corpus             &                  & Flat & $+0.303$ & $0.59$ & $1.96$ & $.039^{*}$ \\
($df=10$)       & Utterance length & Random & $+0.217$ & $0.75$ & $2.47$ & $.016^{*}$ \\
                &                  & Flat & $+0.192$ & $0.68$ & $2.26$ & $.024^{*}$ \\
                & Lexical density  & Random & $+0.248$ & $0.60$ & $1.99$ & $.037^{*}$ \\
                &                  & Flat & $+0.253$ & $0.61$ & $2.03$ & $.035^{*}$ \\
\bottomrule
\end{tabular}
\end{table}

\section{Conversational Pace Matching Policy}
\label{sec:policy}

\begin{figure}[t]
    \centering
    \includegraphics[width=\linewidth,
      alt={Diagram of the conversational pace-matching policy. User speech is first pooled over recent conversational history and used to compute pace-matching targets. The policy produces separate targets for speech rate, lexical density, and utterance length. Speech rate controls the text-to-speech system, while lexical-density and utterance-length targets guide LLM response generation. The generated text is then synthesized by the text-to-speech system to produce the robot's spoken response.}]{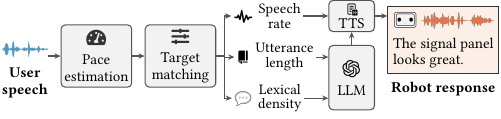}
    \caption{Conversational pace matching policy: the user's pooled speech rate, utterance length, and lexical density set matching targets for the robot's speech synthesis and response generation.}
    \Description{Diagram of the conversational pace-matching policy. User speech is first pooled over recent conversational history and used to compute pace-matching targets. The policy produces separate targets for speech rate, lexical density, and utterance length. Speech rate controls the text-to-speech system, while lexical-density and utterance-length targets guide LLM response generation. The generated text is then synthesized by the text-to-speech system to produce the robot's spoken response.}
    \label{fig:policy}
\end{figure}

Based on the findings from Study~1, we develop a conversational pace-matching robot policy that follows the user's conversational adaptation style, as illustrated in Fig.~\ref{fig:policy}. The policy maintains online estimates of the user's speech rate, lexical density, and utterance length, translates these estimates into corresponding behavioral targets for the robot, and realizes the targets through response generation and speech synthesis.

\subsection{Online Pace-Matching Targets}
\label{sec:targeting}

We first estimate the user's current conversational pace and convert these estimates into continuous behavioral targets for the robot. Consistent with Study~1, we track three dimensions: speech rate, utterance length, and lexical density. To capture recent conversational behavior while reducing sensitivity to individual turns, we aggregate each dimension over a rolling one-minute window. Short backchannels (e.g., ``yeah'') and other non-substantive utterances (e.g., ``so, um'') are excluded from the estimates.

For each of the three pace measures ($k$), we define a human reference ($r_k$) and a robot base value ($b_k$). The human references and the adaptation coefficients $\alpha_k$ (below) were calibrated on pilot sessions (Appendix~B.2). The robot base values represent its natural, non-adaptive behavior. Specifically, for speech rate, $b_k$ corresponds to the native speech rate of the TTS system. For utterance length and lexical density, we use the same datasets used in Study~1 to sample target turns, provide the preceding dialogue as context, and have the LLM generate the next response without any pace-control instructions. The resulting responses characterize the model's natural utterance length and lexical density and are used to determine the corresponding robot base values. See Appendix~B for additional details.

The policy then adapts the robot according to the user's deviation from the human reference:
\begin{equation*}
    y_{k,t} = b_k + \alpha_k (x_{k,t}-r_k)
\end{equation*}

where $x_{k,t}$ is the user's pooled state, $y_{k,t}$ is the robot's target, and $\alpha_k$ controls the degree of adaptation. The base value $b_k$ anchors the robot at its natural behavior when the user is at the human reference, allowing the robot to shift from this baseline in proportion to the user's deviation and synchronize its conversational pace with the user, motivated by prior work on conversational entrainment~\cite{cohn2021speech,kory2019exploring}. The same formulation is applied to all three pace measures, with measure-specific parameters reflecting their different behavioral ranges and characteristics.

\subsection{Pace-Matching Implementation}
\label{sec:realization}
While the same target-setting mechanism governs all three pace measures, they require different forms of actuation. Speech rate can be directly controlled during speech synthesis, whereas utterance length and lexical density are shaped during generation.

\textbf{Speech Rate.}
The target speech rate is realized through the TTS system's speech-rate parameter. For each response, we estimate the number of words in the generated response and convert the desired WPM target into a response-specific TTS speech-rate multiplier. This allows the robot to adjust its delivery rate while preserving the content of the response.

\textbf{Utterance Length.}
The target utterance length is incorporated as a constraint during LLM response generation. The target number of words is provided to the response generator, which is instructed to produce a response of the specified length while addressing the current conversational context. Thus, the robot adapts how much it contributes to each turn while maintaining the same conversational function and task context.

\textbf{Lexical Density.}
Lexical density is controlled through candidate generation and selection. Rather than directly specifying a content-word ratio, we generate responses in parallel using different linguistic registers. For example, lower-density registers use fuller phrasing with more function words, while higher-density registers favor more specific nouns, verbs, and varied vocabulary (see Appendix~B.3). We measure each candidate using the same lexical-density metric as in Study~1 and select the response that best matches the lexical-density target.

Based on a pilot study with 8 participants, we set bounds on the pace-matching targets to avoid extreme values caused by noisy or atypical user estimates and maintain natural robot behavior. Speech rate is bounded to 80--300 WPM and utterance length to 300 words.

\subsection{Robot Implementation}

The system is implemented on the M robot~\cite{antony2026introducing}, an open-source tabletop social robot, using ROS~2 Humble. Real-time Google Cloud Speech-to-Text provides incremental transcripts and word-level timing, from which the user's speech rate, utterance length, and lexical density are estimated. These estimates are used to calculate the corresponding pace-matching targets described above. The speech-rate target is realized through Google Cloud Text-to-Speech, while the utterance-length and lexical-density targets are incorporated into response generation. GPT-5.4 mini is used for response generation, balancing response latency and quality, and NLTK is used for lexical analysis and content-word identification. More implementation details and the LLM prompts are provided in Appendix~B.

\section{Study 2: Evaluating Conversational Pace Matching in Human--Robot Teaming}
To evaluate how well the pace-matching robot adapts to changing interaction dynamics, we tested it in a collaborative human--robot teaming setting and compared it with a non-adaptive baseline.

\subsection{Hypotheses}

We hypothesize that adapting the robot’s conversational pace to its
human partner will improve the interaction along four aspects:

\textbf{H1: Pace matching will improve perceived conversational 
pace.} Participants will perceive the pace-matching robot's 
conversational behavior as better suited to the ongoing 
interaction than the baseline's. This hypothesis is motivated 
by prior work showing that greater speech-rate convergence 
is associated with higher conversational 
quality~\cite{wynn2022rhythm}.

\textbf{H2: Pace matching will reduce the number of 
interruptions.} We expect that by adapting its conversational 
pace to the participant's ongoing communication needs, the 
robot will reduce the participant's need to interrupt its 
speech.

\textbf{H3: Pace matching will improve perceptions of the robot as a
  collaborative partner.}
  Participants will perceive the pace-matching robot as a better teammate and a
  preferred collaborator. Prior work links speech-rate convergence to greater cooperation, acceptance, competence, social attractiveness, and affinity~\cite{manson2013convergence,street1984speech,natale1975convergence}. We therefore expect pace matching to improve perceptions of the robot as a collaborative and capable partner.

\textbf{H4: Pace matching will improve the collaborative task experience.} Participants will feel more positive about the collaboration outcome and more confident in the team's final decision with the pace-matching robot. Given evidence that linguistic and interpersonal coordination can benefit collective decision-making and task outcomes in human--human interaction~\cite{fusaroli2012coming,beres2026interpersonal}, with related HRI work showing similar benefits from speech entrainment~\cite{lubold2018automated}, we expect pace matching to improve perceived task outcomes and decision confidence.

\subsection{Conditions}
We manipulate the robot's conversational behavior along the three pace dimensions: speech rate, utterance length, and lexical density. In the \textbf{pace-matching condition} (Ours), the robot continuously monitors and adjusts these dimensions according to the user's recent conversational pace using the pace matching policy described in Section~\ref{sec:policy}. In the \textbf{baseline condition}, the robot uses the default dialogue policy without deliberate control of these three pace measures. Specifically, speech is synthesized at the default TTS speech rate (1.0$\times$), while utterance length and lexical density are left to the LLM's default response behavior without any additional prompt constraints. Both conditions use the same base prompt, language model, and task context for dialogue generation, so that any
difference between them is attributable to pace control alone.

\subsection{Experimental Task}

To evaluate the conversational pace-matching robot, we adopt a human--robot co-decision-making task based on the established survival-ranking paradigm~\cite{kidd2003sociable,chidambaram2012designing,cao2025interruption}. The participant and robot jointly select and rank a set of items according to their value for survival, requiring them to exchange reasoning, negotiate priorities, and reach a shared decision. The robot is initialized with its own preferences and reasoning about the items, allowing it to actively contribute opinions throughout the discussion.

To induce a controlled change in conversational demands, we introduce a mid-task event that increases the urgency of the interaction (Fig.~\ref{fig:teaser}), drawing on prior work showing that teams adapt their coordination under time pressure~\cite{serfaty1993adaptation,entin1999adaptive}. Initially, no time limit is imposed, and the team is instructed to submit its ranking whenever it is satisfied with the result. Midway through the task, a scenario-specific alert visible \emph{only to the participant} introduces an urgent development and a deadline, encouraging a change in the participant's conversational behavior to which the robot can adapt.

We instantiate the task in two parallel scenarios, \textbf{Arctic Survival} and \textbf{Desert Survival}, with the same interaction format, number of items, and decision structure. In our within-subjects design, each participant completes both scenarios, once with the pace-matching robot and once with the non-adaptive baseline. Task--condition assignment and presentation order are counterbalanced across participants.

\subsection{Study Procedure}

After providing consent, participants complete a demographics questionnaire. They then complete a practice task to familiarize themselves with the robot and interaction interface. Participants subsequently complete the two survival-ranking tasks in counterbalanced order, each with a different robot condition, and complete the post-task questionnaire immediately after each task. After both tasks, participants answer two forced-choice questions
indicating which robot version they would prefer to collaborate with on the
same task again and on different tasks in general. The session
concludes with a semi-structured interview in which participants reflect on their experiences with, perceived differences between, and preferences for the two robot conditions.

\subsection{Participants} 

An a priori power analysis using G*Power indicated that a minimum
of 34 participants was required to detect a medium effect size
($d_z = .50$) with a statistical power of .80 at a significance
level of $\alpha = .05$. To increase statistical power, we aimed
to recruit 45 participants from the local community via electronic
community newsletters and mailing lists. Due to two no-shows,
our final sample consisted of 43 participants (19 female, 22 male,
2 chose not to disclose). Participants were between 18 and 53 years old ($M = 23.42$, $SD = 5.58$) and represented a range of academic backgrounds. Participants reported relatively frequent use of conversational generative AI ($M = 4.05$, $SD = 1.09$), but limited experience interacting with conversational robots ($M = 1.14$, $SD = 0.64$). Both measures used a five-point frequency scale ranging from 1 (less than once a month) to 5 (daily). Each study session lasted approximately 40 minutes, and participants received \$15.00 per hour as compensation. The study was approved by our institutional review board (IRB).

\begin{figure}[t]
    \centering
    \includegraphics[width=\linewidth,
      alt={The study setup consists of two panels. The left panel shows a participant seated at a desk interacting with a tabletop social robot and a computer displaying the shared task interface. The right panel shows an enlarged view of the shared Arctic Survival task interface. The interface contains task instructions on the left, a ranked list of items currently placed in the team's backpack in the center, and a list of available survival items on the right. Participants can add items to the backpack and reorder them to create a joint survival ranking with the robot.}]{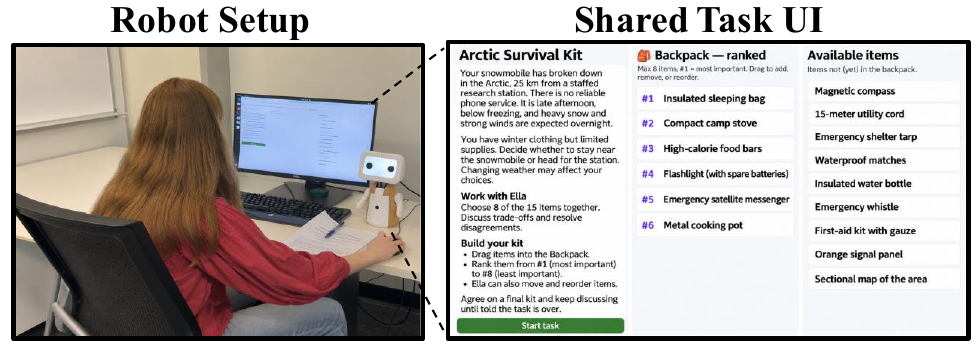}
    \caption{Study setup. Left: a participant collaborates with the robot through a shared screen. Right: the shared task interface, where participants rank survival items.}
    \Description{The study setup consists of two panels. The left panel shows a participant seated at a desk interacting with a tabletop social robot and a computer displaying the shared task interface. The right panel shows an enlarged view of the shared Arctic Survival task interface. The interface contains task instructions on the left, a ranked list of items currently placed in the team's backpack in the center, and a list of available survival items on the right. Participants can add items to the backpack and reorder them to create a joint survival ranking with the robot.}
    \label{fig:setup}
\end{figure}

\subsection{Measures}
\label{sec:metrics}

We evaluate the effects of conversational pace matching 
using four measures derived from post-task questionnaires 
and logged interaction data.

\begin{itemize}[leftmargin=*]
    \item \textbf{Perceived conversational pace} 
    (6 items, Cronbach's $\alpha = .85$) captures whether 
    the robot's speech rate, amount of information presented 
    at one time, and response length suited the moment.

    \item \textbf{Number of interruptions} measures 
    the number of instances in which the participant 
    interrupted the robot while it was speaking, computed from the logged interaction data.

    \item \textbf{Perceived teamwork} 
    (9 items, $\alpha = .93$) captures participants' 
    perceptions of the robot as a trustworthy, dependable, 
    cooperative, responsive, and capable teammate, measured 
    using the scale from Stiber et al.~\cite{stiber2024forging}.

    \item \textbf{Perceived task outcome \& confidence} 
    (3 items, $\alpha = .78$) captures perceived success 
    in the collaborative task and confidence in the team's 
    final decision.
\end{itemize}

After completing both tasks, participants answered
two forced-choice questions indicating which robot they would prefer
to collaborate with when repeating the same task and when working
on different tasks in general.

\section{Study 2: Findings}
\label{sec:study2_findings}

All comparisons are within-participant 
($N = 43$). We assessed the normality of paired differences using 
Shapiro--Wilk tests and conducted two-sided paired $t$-tests for 
all measures except the number of interruptions, for which we 
used a two-sided Wilcoxon signed-rank test due to a violation of 
the normality assumption ($W = .91$, $p = .003$). We applied the 
Holm--Bonferroni correction across the four hypothesis tests, 
with statistical significance assessed at an adjusted $p < .05$. 
Effect sizes are reported as Cohen's $d_z$ for paired $t$-tests 
and $r$ for the Wilcoxon signed-rank test. Detailed results for 
all four measures are reported in Table~\ref{tab:subjective}.

\subsection{Manipulation Check}

To assess whether the mid-task warning induced a change in participants'
conversational pace, we compared the three pace measures before and after the
warning using two-sided participant-level sign-flip tests. We considered user
turns containing at least three seconds of speech to reduce unstable estimates
from brief utterances. Speech rate increased from 157.0 to 171.6 WPM
($p=.005$), while lexical density increased from 43.6\% to 46.9\%
($p=.021$). In contrast, utterance length decreased from 25.56 to 18.94 words
($p=.002$). These results indicate a significant shift across all three
measures of conversational pace following the warning.

To assess whether the robot successfully matched the participant's conversational pace with our policy, we ran a manipulation check across the three pace measures. Participant states were estimated online from real-time Google Streaming ASR, while the robot behaviors were measured from the generated responses. Within-session Pearson correlations between participant states and corresponding robot behaviors were aggregated using Fisher's $z$ transformation and tested at the participant level. All three dimensions showed positive tracking: speech rate, $r = .973$, 95\% CI $[.958, .982]$; lexical density, $r = .229$, 95\% CI $[.123, .332]$; and utterance length, $r = .462$, 95\% CI $[.289, .604]$, with all $p$-values $< .001$.

\begin{table}[t]
\caption{Comparison of the pace-matching robot (Ours) and the
non-adaptive baseline ($N = 43$). All questionnaire measures
use seven-point scales. Test statistics and effect sizes are
reported as $t$ and Cohen's $d_z$ for paired $t$-tests
($df = 42$), and $W$ and $r$ for the Wilcoxon signed-rank
test (number of interruptions).
$^{*}p<.05$, $^{**}p<.01$, $^{***}p<.001$.}
\label{tab:subjective}
\small
\setlength{\tabcolsep}{3pt}
\begin{tabular}{@{}lccrrl@{}}
\toprule
Measure & Ours & Baseline & Test & Effect & Adj. \\
        & $M$ ($SD$) & $M$ ($SD$)
        & $t$, $W$ & $d_z$, $r$ & $p$ \\
\midrule
\emph{Perc.\ conv.\ pace}
    & 4.46 (1.3) & 3.03 (1.2)
    & $5.11$ & $0.78$ & $<.001^{***}$ \\
\emph{No.\ of interruptions}
    & 2.58 (2.88) & 4.79 (4.55)
    & $104$ & $0.58$ & $.002^{**}$ \\
\emph{Perc.\ teamwork}
    & 4.70 (1.3) & 4.15 (1.4)
    & $2.41$ & $0.37$ & $.041^{*}$ \\
\emph{Task outcome \& conf.}
    & 4.70 (1.3) & 4.91 (1.4)
    & $-0.71$ & $-0.11$ & $.484$ \\
\bottomrule
\end{tabular}
\end{table}

\subsection{Pace of Pace-Matching Robot Is Better Suited to the Moment}
\label{sec:study2_matching}

\begin{figure}
    \centering
    \includegraphics[width=0.85\linewidth,
      alt={Four bar charts arranged in two rows of two, each comparing the baseline condition on the left with the pace-matching condition on the right. Bars show condition means with standard-error bars, and individual participants are overlaid as scattered dots. In the top row, perceived conversational pace increases from 3.03 to 4.46, and the number of interruptions decreases from 4.79 to 2.58. In the bottom row, perceived teamwork increases from 4.15 to 4.70, while perceived task outcome and confidence decreases slightly from 4.91 to 4.70. A significance bracket appears above each pair, marked p less than .001, p equals .002, p equals .041, and not significant, respectively. Participant dots show substantial variability and overlap between conditions across all four measures.}]{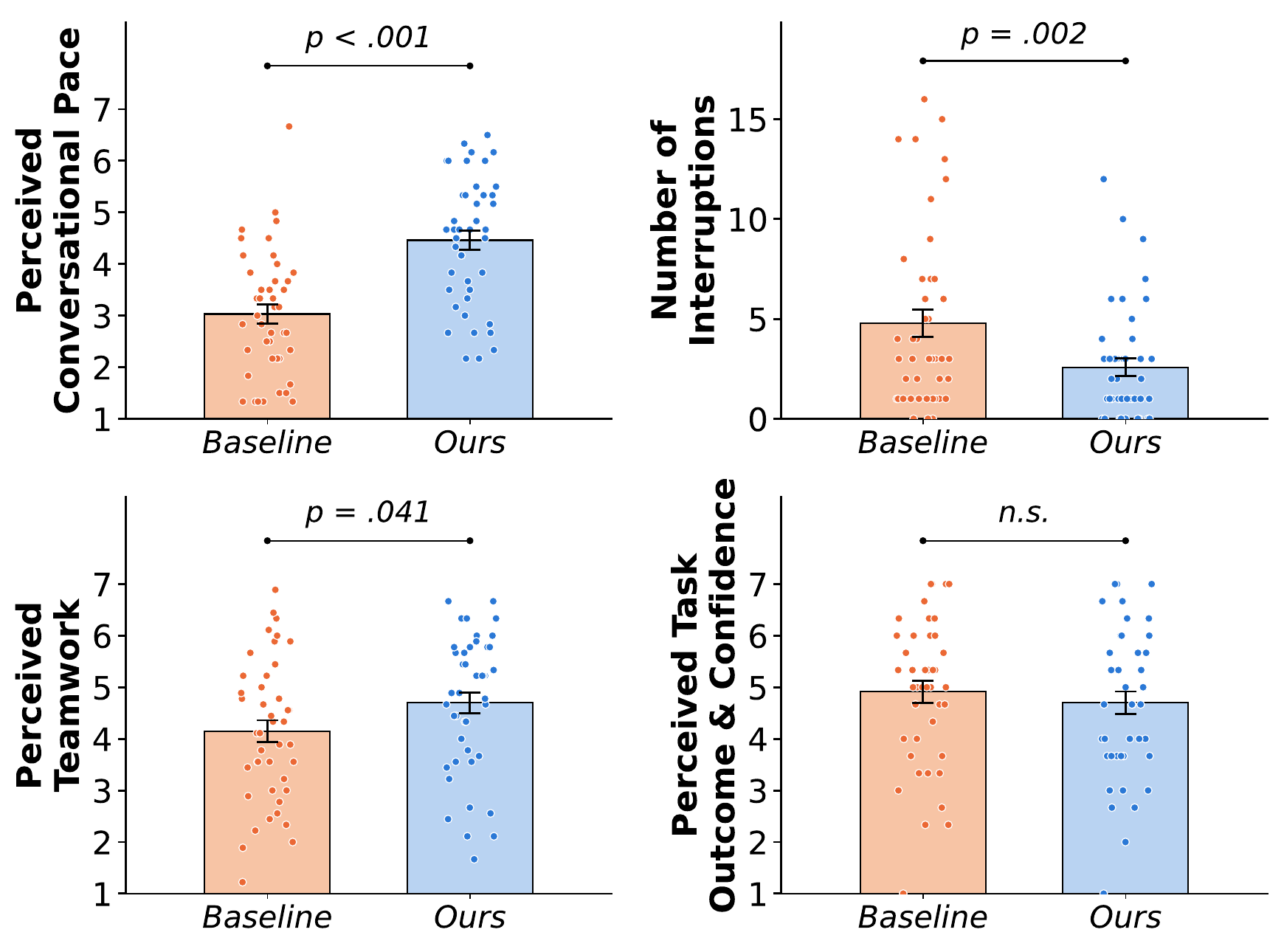}
    \caption{Effects of conversational pace matching on human--robot
    collaboration. Bars represent means with standard errors, and
    dots represent individual participants.}
    \Description{Four bar charts arranged in two rows of two, each comparing
    the baseline condition on the left with the pace-matching condition on the
    right. Bars show condition means with standard-error bars, and individual
    participants are overlaid as scattered dots. In the top row, perceived
    conversational pace increases from 3.03 to 4.46, and the number of
    interruptions decreases from 4.79 to 2.58. In the bottom row, perceived
    teamwork increases from 4.15 to 4.70, while perceived task outcome and
    confidence decreases slightly from 4.91 to 4.70. A significance bracket
    appears above each pair, marked p less than .001, p equals .002,
    p equals .041, and not significant, respectively. Participant dots
    show substantial variability and overlap between conditions across
    all four measures.}
    \label{fig:conv-dynamics}
\end{figure}

The robot's behavioral adaptation was reflected in participants' 
ratings of \textbf{perceived conversational pace}. As shown in 
Table~\ref{tab:subjective} and Figure~\ref{fig:conv-dynamics}, 
participants rated the pace-matching robot's conversational pace 
as significantly better suited to the moment than the baseline's 
($p < .001$, $d_z = 0.78$). This result shows that our pace-matching 
policy not only adapted the robot's conversational behavior but 
also produced changes that participants perceived as appropriate 
to the ongoing interaction, supporting \textbf{H1}.

\subsection{Participants Interrupted the Pace-Matching Robot Less Often}
\label{sec:study2_interruptions}

The improved conversational fit was also reflected in participants' 
interaction behavior. Participants interrupted the pace-matching 
robot significantly fewer times than the baseline robot 
($p = .002$, $r = .58$; Table~\ref{tab:subjective}, 
Fig.~\ref{fig:conv-dynamics}). This finding
suggests that pace matching facilitates a smoother conversational
flow, with participants feeling less need to intervene or redirect
the conversation when the robot's conversational pace better
aligns with their communication needs, supporting \textbf{H2}.

\subsection{Participants Perceived the Pace-Matching Robot as a Better Teammate}

Participants rated the pace-matching robot significantly higher on 
\textbf{perceived teamwork} than the non-adaptive baseline 
($p = .041$, $d_z = .37$; Table~\ref{tab:subjective}, 
Fig.~\ref{fig:conv-dynamics}). This finding suggests that the benefits of conversational pace matching extend beyond conversational dynamics to participants' 
perceptions of the robot as a collaborative partner. By adapting its 
conversational pace to the participant, the robot was perceived as 
a more trustworthy, responsive, cooperative, and capable teammate, 
supporting \textbf{H3}.

\begin{figure}[t]
    \centering
    \includegraphics[width=0.95\linewidth,
      alt={Two panels side by side. Left panel: two stacked bar charts showing the percentage of participants who preferred each robot condition. For repeating the same task, 33 participants (76.7\%) preferred the pace-matching robot and 10 (23.3\%) preferred the baseline. For different tasks in general, 27 participants (62.8\%) preferred the pace-matching robot and 16 (37.2\%) preferred the baseline. Right panel: a scatter plot with one dot per participant; the horizontal axis is the change in perceived conversational pace (Ours minus Baseline) and the vertical axis is the change in perceived task outcome and confidence. The dots trend upward, and a solid linear fit line rises from lower left to upper right.}]{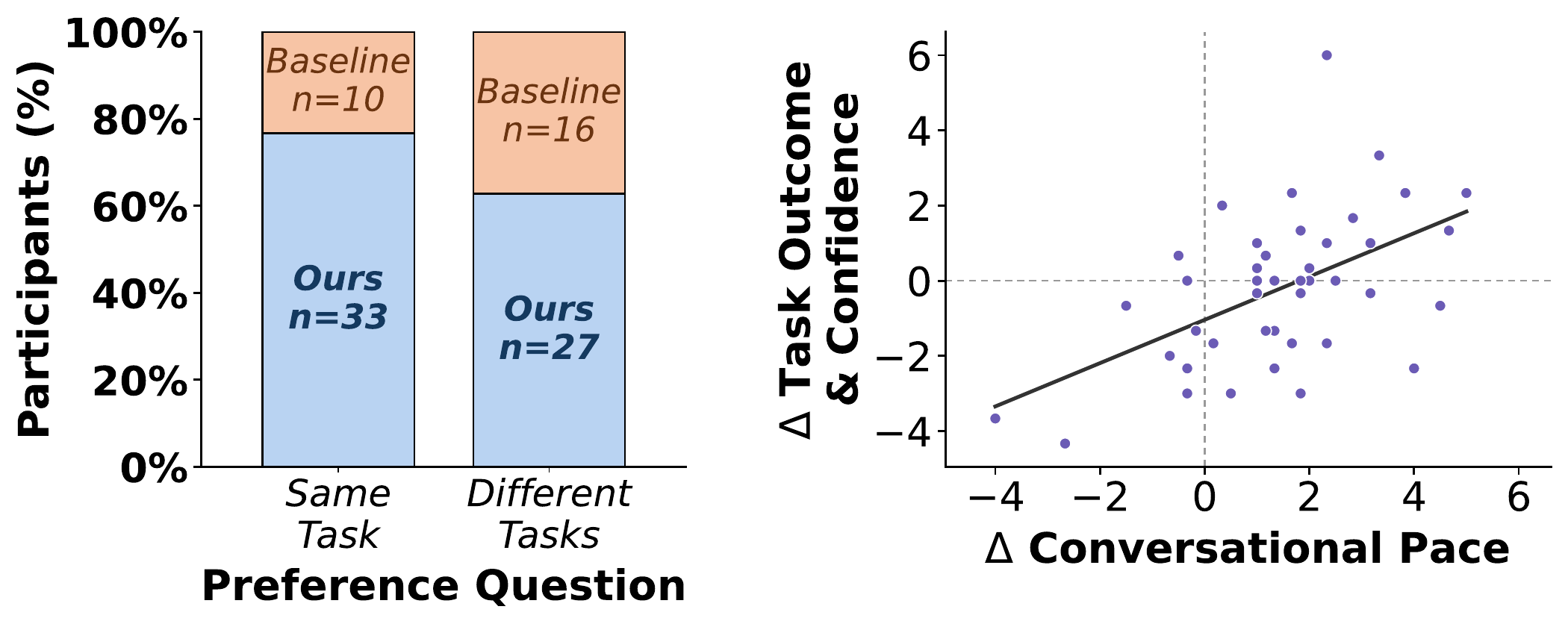}
    \caption{Left: Collaboration preferences for working on the same task again
    and on different tasks in general. Right: Within-participant change
    ($\Delta$ = Ours $-$ Baseline) in perceived conversational pace vs.\
    perceived task outcome and confidence; the line is a linear fit. $N = 43$.}
    \Description{Two panels side by side. Left panel: two stacked bar charts
    showing the percentage of participants who preferred each robot condition.
    For repeating the same task, 33 participants (76.7\%) preferred the
    pace-matching robot and 10 (23.3\%) preferred the baseline. For different
    tasks in general, 27 participants (62.8\%) preferred the pace-matching robot
    and 16 (37.2\%) preferred the baseline. Right panel: a scatter plot with one
    dot per participant; the horizontal axis is the change in perceived
    conversational pace (Ours minus Baseline) and the vertical axis is the
    change in perceived task outcome and confidence. The dots trend upward,
    and a solid linear fit line rises from lower left to upper right.}
    \label{fig:preference-task}
\end{figure}

Participants' collaboration preferences further reflected
this pattern. As shown in Fig.~\ref{fig:preference-task}, 33 of 43
participants (76.7\%) preferred the pace-matching robot for repeating
the same task, and 27 of 43 participants (62.8\%) preferred it
for different tasks in general. These results suggest that
participants not only perceived the pace-matching robot as a better
teammate but also favored it for future collaboration.

\subsection{Pace Matching Does Not Significantly Improve Perceived 
Task Outcome and Confidence}

Participants' ratings of \textbf{perceived task outcome and confidence}
did not differ significantly between the pace-matching and baseline
conditions ($p = .484$, $d_z = -.11$; Table~\ref{tab:subjective},
Fig.~\ref{fig:conv-dynamics}), providing no support for \textbf{H4}.
However, an exploratory analysis of within-participant differences
revealed a positive association between conversational
pace and task outcome and confidence
($\rho = .47$; Fig.~\ref{fig:preference-task}). Participants who perceived
greater improvements in the robot's conversational pace also tended
to report more positive task outcomes and greater confidence in
the team's final decision.

\section{Discussion}

\subsection{Why People Prefer Pace-Matching Robots}
Pace adaptation helped the robot better fit the
changing demands of the interaction (Fig.~\ref{fig:conv-dynamics}), supporting \textbf{H1}. Participants described robot responses as ``\textit{more appropriate for a fast-paced situation},'' and they interrupted the pace-matching robot less often (Fig.~\ref{fig:conv-dynamics}), supporting \textbf{H2}. This better conversational fit supported a more productive sense of collaboration and improved participant perceptions of the robot as a collaborator (Fig.~\ref{fig:conv-dynamics}), supporting \textbf{H3}. Participants described more effective back-and-forth discussion, with one calling the adaptive robot ``\textit{more knowledgeable and going back and forth with me},'' while another reported asking the adaptive robot more questions because ``\textit{I trust that I would get response that move us away from the wrong direction}.'' These accounts indicate that pace matching may make the robot feel more responsive and capable as a collaborator.

Although some participants described decision-making benefits, e.g., ``\textit{we were able to reach an agreement more quickly},'' we found no significant difference in perceived task outcome and confidence, providing no support for \textbf{H4}. One possible explanation is that the experimental task does not have a concrete ground truth, making task performance difficult to judge. Moreover, the two conditions may have supported decision-making confidence in different ways. The baseline offered more detailed reasoning, while the pace-matching robot enabled more back-and-forth discussion. These benefits may have offset each other in participants' overall confidence in the final decision.

\subsection{Pace Adaptation as a Double-Edged Sword}

Conversational pace adaptation can be a double-edged sword. On the one hand, our results show that matching the user's pace can support smoother conversational dynamics and a better human--robot collaboration experience, with participants perceiving the adaptive robot as a better teammate. On the other hand, these benefits may also inflate perceptions of the robot's capabilities. Participants rated the pace-matching robot as a better teammate, on a scale that includes perceived capability and dependability, even though both conditions used the same underlying language model and task knowledge (Section~\ref{sec:study2_findings}). Similar concerns have been raised in HRI, where social cues such as robot authority can increase trust or compliance independently of robot correctness~\cite{karli2023if}. Pace adaptation should therefore be designed carefully so that improved conversational fit does not lead users to overestimate the robot's reliability or expertise.

More broadly, pace adaptation can shape interaction dynamics rather than simply respond to them. Adjusting speed or information density may influence users’ urgency, attention, and decisions, so pace matching should be balanced with user agency and interaction context. Our findings further suggest that adaptation should prioritize contextual fit over maximizing similarity: although faster, more concise responses were often preferred under time pressure, some participants expected the robot to remain calm as their own urgency increased. Future systems should therefore consider task, social, and individual context when deciding whether and how strongly to match a user’s pace.

\subsection{Limitations and Future Work}

The observed effects were small to medium, and our sample was relatively small. Whether these effects generalize across populations and tasks remains to be tested. In the pace-matching policy, the three dimensions were adapted jointly. Ablating them individually would further clarify which contributes to the observed benefits. Our evaluation also focused on co-located, screen-based decision-making, leaving open whether pace matching similarly benefits physical collaboration and distributed human-robot teaming. In addition, the current policy is entirely user-driven: the robot follows changes in the user's conversational pace but never initiates them. Mixed-initiative adaptation, in which the robot deliberately adjusts its pace to shape or support the interaction, is a natural extension of mixed-initiative approaches in human-robot collaboration~\cite{baraglia2016initiative}. Finally, the policy relies primarily on transcribed speech and does not account for individual or contextual factors that may determine when pace matching is desirable. Incorporating such factors, along with multimodal cues such as prosody, facial expression, gaze, and gesture, could move robots beyond direct pace matching toward context-aware conversational adaptation~\cite{andrist2015look}.

\begin{acks}
This work is in part supported by National Science Foundation awards 2141335 and 2143704.

\noindent \textbf{AI Statement.} Generative AI assisted with figure mockups, table formatting,
copyediting, and study interface design; the authors verified all
AI-assisted content.

\noindent \textbf{CRediT author statement.} Conceptualization SC, YY, BL, CH;
methodology YY, BL, SC; software YY; investigation YY, BL, SC, KG, SB;
analysis BL, YY; writing all; supervision CH, TS; funding CH.
\end{acks}

\bibliographystyle{ACM-Reference-Format}
\balance
\bibliography{ref}

\end{document}